\documentclass[10pt,twocolumn,letterpaper]{article}

\usepackage[margin=0.68in]{geometry}
\usepackage{times}
\usepackage{balance}

\usepackage{microtype}
\usepackage{amsmath,amssymb,amsfonts}
\usepackage{booktabs}
\usepackage{algorithm,algpseudocode}
\usepackage{multirow}
\usepackage{array}
\usepackage{graphicx}
\usepackage{xcolor}
\usepackage{enumitem}
\usepackage{tikz}
\usepackage{colortbl}
\usepackage{titlesec}
\titleformat*{\section}{\large\bfseries\raggedright}
\titleformat*{\subsection}{\normalsize\bfseries\raggedright}

\definecolor{sea}{HTML}{00746F}
\definecolor{ink}{HTML}{21374E}
\definecolor{clay}{HTML}{BC502F}
\newcommand{\tabstyle}{\footnotesize\renewcommand{\arraystretch}{1.10}\arrayrulecolor{ink!65}\setlength{\tabcolsep}{2pt}}
\usetikzlibrary{arrows.meta,positioning,shapes.geometric,fit,backgrounds,plotmarks}
\usepackage[colorlinks=true,linkcolor=sea,citecolor=sea,urlcolor=sea]{hyperref}

\setlist[itemize]{leftmargin=*,nosep}
\setlist[enumerate]{leftmargin=*,nosep}
\title{\textbf{Online-Instant2DGS: Persistent, Oriented, and Transactional\\2D Gaussian Splatting for High-Speed Online Surface Mapping}}

\author{
  Junlin Dai\\
  \small University of Chinese Academy of Sciences (UCAS)\\
  \small \texttt{daijunlin26@mails.ucas.ac.cn}
}

\date{\small Preprint --- December 2026}

\begin{document}
\maketitle
\raggedbottom

\begin{abstract}
A surface mapper can learn a new room and damage the one it just left in the same update. We present \textbf{Online-Instant2DGS}, a GPU engine for online surface reconstruction from posed RGB-D streams. On eight Replica scenes, \textbf{Standard} matches the 15 incremental steps of the 2DGS-SLAM mapper and runs \textbf{23.59$\times$} faster (18.14\,ms/frame). \textbf{Fast} adapts the budget to 3--9 steps and reaches \textbf{41.83$\times$} (10.23\,ms/frame). Both improve final depth accuracy, although immediate depth error rises by about 2\,mm. We orient each disk toward its first observer and enforce one-sided visibility throughout mapping. Across six ScanNet and two Replica scenes, this reduces mean early-view drift by 55\% under Standard and 74\% under Fast. At readout, a second depth moment flags rays with widely separated contributions, improving mesh F1 by 0.63--2.18 percentage points on three ScanNet scenes. For lasting scene changes, applications can preview edits before committing them and invalidate stale observations so replay does not undo the edit.
\end{abstract}

\section{Introduction}
\label{sec:intro}

A robot maps a hallway and turns into the next room. Pause the stream and ask the map for the depth of the hallway wall from the robot's original viewpoint. Ask again after the robot has mapped the room. The camera pose is identical, and the wall has not moved. Why has the predicted depth changed?

In 2D Gaussian Splatting (2DGS)~\cite{huang20242dgs}, a natural precaution is to stop older disks from expanding. But what would the new room lose? In a retrospective test on ScanNet \texttt{0106}, we used half of the diagnostic cameras to identify disks whose expansion helped late views at the expense of early ones. On the other half, reversing just that expansion reduced early depth error by $29.16$\,mm and increased late error by $44.21$\,mm (Sec.~\ref{sec:diagnostic}). A single score on the finished map hides this tradeoff.
\begin{quote}\vspace{-2pt}
\emph{How can an online surface mapper rapidly absorb new observations without corrupting previously reconstructed geometry?}
\vspace{-2pt}\end{quote}

\paragraph{Making time for old views.}
Instead of freezing old geometry, we can revisit old views. But each replay competes with the incoming frame for time. Building on InstantGS~\cite{kim2026instantgs}, we reuse the GPU workspace and captured graphs as the map grows. With replay, a 15-step update averages $18.14$\,ms on Replica, including amortized initialization (Table~\ref{tab:replica}).

Even with replay, a new disk can intercept an old ray. Consider a thin partition. A disk fitted inside the room can appear to cover the wall from the hallway, causing the mapper to skip a sample there. By the time we render the final image, that opportunity is gone. Before letting a disk block a sample, we ask \emph{which side did the camera observe?} We orient each disk toward its first observer.

Even two front-facing surfaces can contribute equally to a pixel, placing its expected depth in empty space. Measuring the spread of their depths lets us flag this ambiguity before mesh fusion.

\paragraph{When remembering becomes a liability.}
A passerby briefly hides a box in the hallway. Later, someone carries it away. The map should keep the box through the first event and remove it after the second. Yet replaying an old image can put it back. Applications can preview and confirm an edit, then exclude obsolete pixels from replay.

\paragraph{Contributions.} Online-Instant2DGS combines four components.\nopagebreak[4]
\begin{itemize}
    \item A persistent CUDA Graph engine combines per-disk ray--plane derivatives, fused RGB-D updates, and tile selection driven by both color and depth.
    \item A single facing test governs which disks can block insertion, receive image gradients, and contribute to a rendered view.
    \item A depth-dispersion readout lets downstream fusion reject ambiguous rays without changing the learned map.
    \item A transactional map separates tentative edits from committed geometry and links each confirmed edit to the observations that must be invalidated.
\end{itemize}

\section{Related Work}
\label{sec:related}

\paragraph{2D Gaussian Splatting and Surface Reconstruction.}
3D Gaussian Splatting (3DGS)~\cite{kerbl20233dgs} brought real-time novel-view synthesis to explicit radiance fields, while 2DGS~\cite{huang20242dgs} collapsed volumetric ellipsoids onto oriented planar tangent disks with exact ray--splat intersection for view-consistent depth and accurate TSDF meshing. Standard offline 2DGS relies on photometric supervision plus depth-distortion and normal-consistency regularizers, treating disks as double-sided during optimization. We adapt 2DGS to strict online RGB-D streaming with fused measured-depth adjoints, birth-oriented one-sided visibility, and along-ray depth dispersion readout.

\paragraph{Graph-Captured High-Speed Splatting Engines.}
InstantGS~\cite{kim2026instantgs} achieved sub-second offline 3DGS training via GPU radix sorting, packed FP16 buffers, quantized Adam states, multi-view super-batches, and a six-slot LRU CUDA Graph wrapper updating arguments via \texttt{cudaGraphExecKernelNodeSetParams}. On incremental novel-view synthesis with i3DGS~\cite{meuleman2026i3dgs}, InstantGS reduced 30-step keyframe latency from $230$ to $24$\,ms ($9.58\times$) on an RTX~5090. The community Instant2DGS port~\cite{instant2dgs2026} extended this infrastructure to planar surfels, pairing with separate offline geometric refinement in Sprint/GGGS~\cite{zhang2026gggs}.

\emph{Implementation lineage.} We independently implemented our online planar operators from the 2DGS formulation~\cite{huang20242dgs} on InstantGS~\cite{kim2026instantgs} (\texttt{e2a14b9}), consulting the community port as an early reference. The six-slot graph cache, argument-update mechanism, and radix primitives originate in InstantGS; persistent online workspaces ($\Delta\text{Graph}=0$ across growing maps and row edits), fused RGB-D analytical adjoints, dual-residual tile gating, birth-oriented one-sidedness, $\sigma_z$ dispersion readout, and GPU transactional storage are our contributions.

\paragraph{Online Gaussian Mapping, SLAM, and Dynamic Scenes.}
Online RGB-D Gaussian systems---including SplaTAM~\cite{keetha2024splatam}, MonoGS~\cite{matsuki2024monogs}, Photo-SLAM~\cite{huang2024photoslam}, PRBonn 2DGS-SLAM~\cite{zhong20262dgsslam}, and GauS-SLAM~\cite{gausslam2025}---embed incremental mapping inside full SLAM pipelines. Among 2D surfel systems, PRBonn 2DGS-SLAM~\cite{zhong20262dgsslam} provides a strong accuracy baseline but executes mapping in PyTorch at several hundred milliseconds per frame, while GauS-SLAM~\cite{gausslam2025} periodically resets local submaps to bound cost. In dynamic environments~\cite{sturm2012tum,palazzolo2019bonn}, naive online mappers bake transient occluders into the persistent map or re-inject erased objects through historical replay. We isolate mapping under controlled poses to measure immediate fit, final quality, early-view retention, geometric uncertainty, and transactional mutability without confounding map behavior with tracker drift.

\section{Methodology}
\label{sec:method}

\begin{figure*}[t]
\centering
\includegraphics[width=\textwidth]{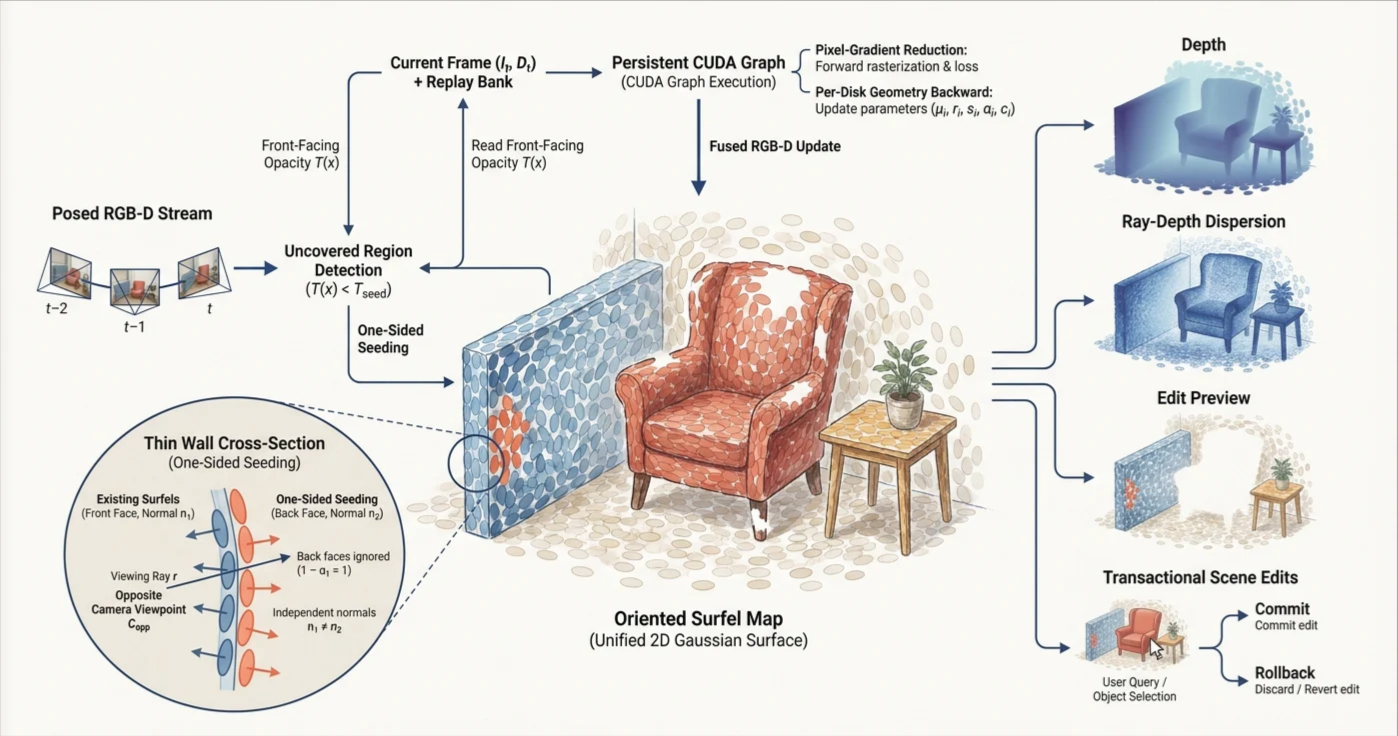}
\caption{\textbf{Overview of Online-Instant2DGS.} The current view queries the map for front-facing opacity before inserting new disks. Persistent CUDA Graphs update the map using the incoming RGB-D frame and sampled past views. The map supports depth and dispersion queries as well as previews of proposed edits. After committing an edit, the application can mask stale pixels in retained views to prevent replay from undoing the change. AI-generated schematic.}
\label{fig:arch}
\end{figure*}

\subsection{Preliminaries}
\label{sec:overview}

Each posed RGB-D frame $(I_t,Z_t,T_t)$ updates a map $\mathcal S$ of Gaussian disks (Fig.~\ref{fig:arch}). $Z_t$ is axial depth and $T_t\in\mathrm{SE}(3)$ maps camera to world coordinates. Disk $i$ stores its center $\mathbf x_i$, log semi-axes $\mathbf u_i$, rotation quaternion $\mathbf q_i$, opacity logit $o_i$, and spherical harmonics through degree one.

\subsection{Persistent High-Throughput Mapping}
\label{sec:persistent}

\paragraph{Persistent execution.}
We retain the six-slot LRU graph cache and radix sort of InstantGS~\cite{kim2026instantgs}. Disk parameters, Adam moments, view slots, and sorting buffers have fixed device addresses. Separate graphs handle sorting and order reuse. We bind the current views and update kernel arguments in place, keeping the active disk count on device.

\paragraph{Ray--plane factorization.}
Let $M=[\mathbf U\ \mathbf V\ \mathbf p]$ contain the scaled tangent axes and center of a disk in camera coordinates. For a ray $\mathbf d$ with unit axial component, the hit satisfies $M(u,v,1)^\top=z\mathbf d$. Multiplication by $C=\operatorname{adj}M$ gives
\begin{equation}
\begin{aligned}
C=\operatorname{adj}M &=
\begin{bmatrix}
(\mathbf V\times\mathbf p)^\top\\
(\mathbf p\times\mathbf U)^\top\\
(\mathbf U\times\mathbf V)^\top
\end{bmatrix},\qquad \mathbf s=C\mathbf d,\\
(u,v,z)&=\frac{1}{s_3}(s_1,s_2,h),\qquad s_3\ne 0 .
\end{aligned}
\label{eq:adjugate}
\end{equation}
Here $h=\det M$. We cache $\Phi(M)=(C,h)$ per disk and view. Each hit requires three dot products and a shared reciprocal.

\paragraph{Shared geometry gradients.}
A disk covering $N$ pixels has $N$ distinct ray intersections but a single geometry Jacobian $\mathrm D\Phi(M)$ in that view. Its adjoint is linear, so we can sum the pixel contributions before differentiating the disk's cross products. Algorithm~\ref{alg:adjoint} reduces the number of geometry Jacobian applications from $N$ to one. The ray traversal still scales with $N$. We write $\bar y=\partial\mathcal L/\partial y$ and handle the projected-center gradient of the screen-space footprint separately.

\begin{algorithm}[t]
\caption{From pixel gradients to a disk gradient}\label{alg:adjoint}
\small
\begin{algorithmic}[1]
\Require Cached disk factors $(C,h)$ and hit gradients $(\bar u,\bar v,\bar z)$
\Statex \textcolor{sea}{\textbf{Per hit on an active tile}}
\State Recover $(u,v,z)$ from the pixel ray $\mathbf d$ using Eq.~\eqref{eq:adjugate}. Reuse the reciprocal $\eta=1/s_3$.
\State Differentiate the shared denominator. Both surface coordinates and depth contribute to its gradient:
\Statex \hfill $\bar s_3=-\eta(u\bar u+v\bar v+z\bar z).$ \hfill\mbox{}
\State Collect the three derivatives in $\bar{\mathbf s}=(\eta\bar u,\eta\bar v,\bar s_3)^\top$.
\Statex \smallskip\textcolor{sea}{\textbf{Across tiles covering the disk}}
\State Accumulate each hit into ten scalars, initialized to zero for the disk:
\Statex \hfill $\bar C\gets\bar C+\bar{\mathbf s}\mathbf d^\top,\quad \bar h\gets\bar h+\eta\bar z.$ \hfill\mbox{}
\Statex \smallskip\textcolor{sea}{\textbf{Once per disk and view}}
\State Backpropagate the two sums through $\Phi$ once:
\Statex \hfill $\bar M=\mathrm D\Phi(M)^*(\bar C,\bar h).$ \hfill\mbox{}
\State \Return the columns of $\bar M$ as gradients of the two tangent axes and the disk center.
\end{algorithmic}
\end{algorithm}

\paragraph{Tile traversal.}
We use conic intersection tests for boxes spanning at most 128 tiles and warp-cooperative conservative filtering for larger boxes. A five-pass radix sort saturates depth keys at 16\,m. The backward kernel traverses 32 diagonal prefixes in a circular buffer.

\paragraph{Fused RGB-D adjoints, scale control, and FP16 Adam.}
For front-to-back weights $w_i=\alpha_i\prod_{k<i}(1-\alpha_k)$, the color pass also computes $A=\sum_i w_i$, $S=\sum_i w_i z_i$, and $D=S/A$ for $A>0$. On pixels with $0.2<Z<8$\,m and $A\ge0.5$, let $g=\lambda_{\rm depth}\ell'(D-Z)/(BHW)$ for an L1 or Huber penalty over a batch of $B$ images of size $H\times W$. Differentiating the normalized depth yields
\begin{equation}
\mathrm d\mathcal L_{\rm depth}=\frac{g}{A}
\sum_i\big[(z_i-D)\,\mathrm d w_i+w_i\,\mathrm d z_i\big].
\label{eq:depth_vjp}
\end{equation}
We fuse both terms into the RGB backward traversal, including opacity effects on later weights.

To limit elongation, we add a gradient to the larger log-scale. For $r_i=\max_j\exp(u_{i,j})$ in meters this is $0$ up to $0.015$, $r_i/(4\times10^5)$ up to $0.060$, and $r_i/(2\times10^4)$ above it. We cap each log-scale at zero after the update. Adam updates $(m,v)$ in FP32 with $(\beta_1,\beta_2)=(0.6,0.9985)$ and stores $(64m,64\sqrt v)$ in FP16 with saturation counters.

\paragraph{Dual-residual tile gating.}
Each nonempty $8\times8$ tile $Q$ accumulates a mean absolute RGB residual $e_c$ and a masked depth residual $e_z$ in meters. The backward pass processes $Q$ at step $j$ if
\begin{equation}
j\in\mathcal{D} \quad\lor\quad e_c\ge 0.03 \quad\lor\quad e_z>0.01.
\label{eq:gate}
\end{equation}
Dense refresh steps are $\mathcal D=\{1,5,9,13\}$ for Standard and $\{1,3,5\}\cap\{1,\dots,K\}$ for Fast. Gating leaves graph topology unchanged.

\paragraph{Bounded global replay.}
We retain recent frames and a 48-view pinned bank. Overflow evicts the interior timestamp minimizing $t_{i+1}-t_{i-1}$. From frame four we draw up to four past views from a shuffled queue. Two in three steps pair a past view with the current one.

\subsection{Birth-Oriented Surface Mapping}
\label{sec:onesided}

\paragraph{Insertion.}
At frame $t$ we render the prior opacity $A_t$ on the current camera and compact eligible sites on a three-pixel grid $G_3$:
\begin{equation}
\mathcal I_t=\{p\in G_3: 0.2<Z_t(p)<8,\ A_t(p)<0.65\}.
\label{eq:seeds}
\end{equation}
We back-project each retained depth, fit a tangent frame from neighboring samples, and adjust the initial footprint using symmetric $3\times3$ depth residuals. A half-turn about the first tangent axis aligns the normal with the observing side when needed, preserving the ellipse.

\paragraph{Visibility.}
We apply the facing test before emitting disk--tile pairs. Only front-facing disks contribute to $A_t$ in Eq.~\eqref{eq:seeds}, so a back face cannot suppress insertion.

For insertion, training, and readout, the test uses the current disk normal $\mathbf n_i$, center $\mathbf x_i$, and camera center $\mathbf c_t$:
\begin{equation}
v_{it} = \mathbf{1}\!\left[\mathbf{n}_i^\top(\mathbf{c}_t - \mathbf{x}_i) > 0\right],
\label{eq:onesided}
\end{equation}
equivalently $\mathbf n^\top\mathbf p<0$ in camera coordinates. We hold the binary decision fixed during differentiation and optimize the orientation of accepted disks. The test requires no additional per-disk state.

\subsection{Geometry-Aware Depth Readout (\texorpdfstring{$\sigma_z$}{sigma\_z})}
\label{sec:sigma}

For $A>0$, the normalized compositing weights $\pi_i=w_i/A$ define a discrete depth distribution. Its variance measures pairwise separation along the ray:
\begin{equation}
\begin{aligned}
\sigma_z^2
&=\sum_i\pi_i(z_i-D)^2\\
&=\sum_{i<k}\pi_i\pi_k(z_i-z_k)^2.
\end{aligned}
\label{eq:spread}
\end{equation}
We accumulate $S_2=\sum_i w_i z_i^2$ alongside $A$ and $S$ during rasterization. This avoids pair enumeration and gives the standard deviation in one pass:
\begin{equation}
\sigma_z=\sqrt{\max\{0,\,S_2/A-D^2\}}.
\label{eq:sigma}
\end{equation}
The default kernel omits $S_2$. Filtering by $\sigma_z$ affects only the depth image passed to fusion.

\subsection{Transactional Map Representation}
\label{sec:transactions}

An edit consists of a stable map $\mathcal S$, a staged layer $\mathcal T$, and a deletion set $\mathcal E\subseteq\mathcal S$. Each stable disk has a 64-bit ID. Staged disks occupy unused rows in the same GPU allocation. A visibility byte marks deletions without changing opacity. A single owner edits the map between frames on one CUDA stream.

\paragraph{Write-isolated updates.}
An exclusion mask sets $Z=-1$ at masked pixels. Upload caches pixel and $3\times3$ DSSIM exclusion flags. Masked samples cannot seed disks or contribute image gradients. We exclude them before accumulating disk activity, so disks with no remaining support receive neither scale updates nor Adam momentum updates.

\paragraph{Non-destructive live composition.}
Let $\mathcal V=(\mathcal S\setminus\mathcal E)\cup\mathcal T$ denote the proposed map. A live query renders $\mathcal V$ while keeping $\mathcal S$ intact. A hole left by a proposed deletion is marked \texttt{unknown}, so a planner can distinguish missing evidence from observed free space.

\paragraph{Frame-boundary transition.}
The application selects one of two transitions:
\begin{equation}
\mathcal M^+=
\begin{cases}
(\mathcal V,\varnothing,\varnothing) & \text{commit},\\
(\mathcal S,\varnothing,\varnothing) & \text{discard}.
\end{cases}
\end{equation}
Commit compacts rows with their stable IDs, appearance, optimizer moments, and birth records, then invalidates cached derivatives. Discard leaves committed parameters and moments unchanged. Rollback is available only before commit.

\subsection{History-Consistent Map Updates}
\label{sec:history}

For an edit at $t_e$, the application supplies the projected edit region $R_k$ in each retained pre-edit view $k<t_e$. We update the exclusion mask $M_k$ by union:
\begin{equation}
 M_k^+(p)=M_k(p)\lor\mathbf 1[p\in R_k].
\end{equation}
We deduplicate the replay bank and recent cache by frame index, set excluded depths to $-1$, clear preprocessing flags, and evict stale GPU slots. Subsequent replay reloads the masked views on demand. Invalidation affects future updates only.

\section{Experiments}
\label{sec:exp}

\begin{table*}[t]
\centering
\caption{\textbf{Fixed-pose RGB-D mapping on an RTX 3090.} We average quality and frame-end memory across scenes. Time is total mapping time per input frame. Speedup uses unrounded totals relative to 2DGS-SLAM~\cite{zhong20262dgsslam} on each dataset. L1 and early-view drift $\Delta$ are in mm, PSNR in dB.}
\label{tab:replica}
\tabstyle
\begin{tabular*}{\textwidth}{@{\extracolsep{\fill}}llrrrrrrrrr@{}}
\toprule
& & \multicolumn{3}{c}{Mapping} & \multicolumn{2}{c}{Immediate} & \multicolumn{3}{c}{Final} & Early\\
\cmidrule(lr){3-5}\cmidrule(lr){6-7}\cmidrule(lr){8-10}
Dataset & Mapper & ms/frame$\downarrow$ & Speedup$\uparrow$ & MiB$\downarrow$ & L1$\downarrow$ & PSNR$\uparrow$ & L1$\downarrow$ & PSNR$\uparrow$ & SSIM$\uparrow$ & $\Delta\downarrow$\\
\midrule
Replica & 2DGS-SLAM & 428.06 & $1.00\times$ & 8152 & \textbf{22.07} & 27.95 & 7.99 & 29.06 & 0.8956 & 2.71\\
(8 scenes) & \textcolor{sea}{\textbf{Standard}} & 18.14 & $23.59\times$ & 1732 & 24.10 & \textbf{31.95} & \textbf{2.24} & \textbf{37.82} & \textbf{0.9673} & $-0.77$\\
& \textcolor{clay}{\textbf{Fast}} & \textbf{10.23} & $\mathbf{41.83\times}$ & 1732 & 24.61 & 31.62 & 2.46 & 37.38 & 0.9652 & $\mathbf{-0.96}$\\
\midrule
TUM RGB-D & 2DGS-SLAM & 316.00 & $1.00\times$ & 7682 & 157.74 & 14.18 & 193.54 & 12.79 & 0.4557 & 36.44\\
(3 sequences) & \textcolor{sea}{\textbf{Standard}} & 11.27 & $28.03\times$ & 1558 & \textbf{31.46} & \textbf{20.74} & \textbf{44.35} & \textbf{16.75} & \textbf{0.6517} & \textbf{4.66}\\
& \textcolor{clay}{\textbf{Fast}} & \textbf{4.08} & $\mathbf{77.50\times}$ & 1558 & 39.84 & 18.93 & 49.42 & 16.39 & 0.6433 & 5.22\\
\bottomrule
\end{tabular*}
\end{table*}

\subsection{Experimental Setup}
\label{sec:setup}

\paragraph{Benchmarks and baseline.}
We compare with 2DGS-SLAM~\cite{zhong20262dgsslam} on eight Replica~\cite{straub2019replica} scenes ($1200\times680$, map $10k$, test $10k+5$, $0\le k<200$) and TUM RGB-D~\cite{sturm2012tum} \texttt{fr1/desk}, \texttt{fr2/xyz}, \texttt{fr3/office} ($640\times480$, even/odd split). All mappers receive identical verified inputs, ground-truth poses and a black background. We bypass tracking, keyframe selection, idle updates and offline refinement.

For retention we use interleaved views of Replica \texttt{room0}, \texttt{office0} and ScanNet~\cite{dai2017scannet} \texttt{0000}, \texttt{0054}, \texttt{0059}, \texttt{0106}, \texttt{0169}, \texttt{0207}.
We test masking and editing on TUM \texttt{walking\_xyz} and Bonn~\cite{palazzolo2019bonn} (\texttt{crowd}, \texttt{placing\_nonobstructing\_box}, \texttt{removing\_nonobstructing\_box}).

\paragraph{Schedules.}
Both operating budgets initialize with $300$ steps and share the exact same renderer and optimizer:
\textbf{Standard} runs $15$ incremental steps per frame (with history, $25$ view evaluations, $15$ on the current frame), matching the step count of 2DGS-SLAM;
\textbf{Fast} scales steps $K\in[3,9]$ via the fraction $r$ of sites on the three-pixel grid admitted for seeding,
\begin{equation}
K = 3 + \sum_{\tau\in\Theta}\mathbf{1}[r\ge\tau],
\end{equation}
with thresholds $\Theta=\{0.0004,0.002,0.015,0.05,0.10,0.18\}$, rotating the starting replay slot by frame index.

\paragraph{Three query times, metrics, and timing.}
We evaluate held-out views \emph{immediately} after the preceding mapping frame and again on the \emph{final} map. Letting $E(M,S)$ be mean depth L1 on camera set $S$, $q=\lfloor N/4\rfloor$, and $S_q$ the first-quarter held-out cameras, paired early-view drift is
\begin{equation}
\Delta = E(M_N, S_q) - E(M_q, S_q).
\end{equation}
For static mapping we report full-image PSNR, SSIM with an $11\times11$ window, and depth L1 over $0.1<Z<8$\,m, assigning zero predicted depth to uncovered pixels. TSDF fusion uses $5/512$\,m voxels, $4$\,cm truncation, a $30$\,m far clip, and no opacity cutoff. On Replica we apply NICE-SLAM~\cite{zhu2022niceslam} frustum culling and $10$\,cm ICP before measuring F1 at $5$\,cm with $200\text{k}$ samples. ScanNet uses native coordinates.

For Table~\ref{tab:replica}, paired methods run sequentially on the same RTX~3090 per scene after a four-frame warm-up and reset. Synchronized mapping time includes initialization and all pushes, excluding decoding, evaluation and meshing. Memory is the maximum frame-end driver sample. We average our three seeds (42--44) within each scene. The baseline runs once per scene (seed 42).

\subsection{Mapping Efficiency and Quality}
\label{sec:exp_main}

\emph{Does speed come from fewer steps?} Matching 15 steps, Standard reaches $23.59\times$ on Replica and $28.03\times$ on TUM. Fast reaches $41.83\times$ and $77.50\times$ (Table~\ref{tab:replica}, 1,600 and 3,312 mapping frames). Views per step, replay, and optimizer work differ. Neither schedule rebuilds graphs after frame two.

\emph{When does the depth advantage appear?} On Replica, Standard reduces final depth L1 from $7.99$ to $2.24$\,mm. Mesh F1 remains close across the baseline, Standard, and Fast ($93.603$, $94.005$, and $93.989\%$), using raw expected depths from all 200 mapping views per scene.

Querying the same Replica cameras immediately reverses the depth ranking (Table~\ref{tab:replica}). Standard gains $4.00$\,dB in immediate PSNR but incurs higher immediate depth error on six of eight scenes. On TUM, both schedules improve depth at both query times. These results apply to the prescribed frame streams. They do not measure end-to-end SLAM speed.

\begin{table*}[t]
\centering
\caption{\textbf{Ablation of birth-oriented one-sidedness across ScanNet and Replica.} Each row pairs two-sided (2S) and birth-oriented one-sided (1S) mapping over three shared seeds (42--44) with identical poses and replay streams. Counts denote mapping/test views; the first six rows are ScanNet sequences (\texttt{\_00}) and the last two are Replica. Early-view drift $\Delta$ evaluates the same first-quarter cameras at both checkpoints. The bottom row summarizes the same 8-scene paired mean under \textbf{Fast}; all $16/16$ scene--budget pairs improve both final L1 and final PSNR.}
\label{tab:side}
\tabstyle
\begin{tabular*}{\textwidth}{@{\extracolsep{\fill}}llrrrrrrrr@{}}
\toprule
& & \multicolumn{2}{c}{Immediate L1 (mm)$\downarrow$} & \multicolumn{2}{c}{Final L1 (mm)$\downarrow$} & \multicolumn{2}{c}{Final PSNR (dB)$\uparrow$} & \multicolumn{2}{c}{Early $\Delta$ (mm)$\downarrow$}\\
\cmidrule(lr){3-4}\cmidrule(lr){5-6}\cmidrule(lr){7-8}\cmidrule(lr){9-10}
Scene & Views & 2S & 1S & 2S & 1S & 2S & 1S & 2S & 1S\\
\midrule
0000 & 558/558 & 41.27 & 42.11 & 26.94 & 25.65 & 18.29 & 18.31 & 1.81 & 1.63 \\
0054 & 662/662 & 44.98 & 47.67 & 43.15 & 39.08 & 25.51 & 25.68 & 14.61 & 7.12 \\
0059 & 179/179 & 87.43 & 86.46 & 45.04 & 42.12 & 17.50 & 17.58 & 11.40 & 9.69 \\
0106 & 233/232 & 73.68 & 72.56 & 98.31 & 64.70 & 16.38 & 16.79 & 82.95 & 31.07 \\
0169 & 202/202 & 62.39 & 62.33 & 42.73 & 42.19 & 18.99 & 19.04 & -4.38 & -4.72 \\
0207 & 199/199 & 87.30 & 87.15 & 34.07 & 32.69 & 18.86 & 18.90 & 5.97 & 5.97 \\
office0 & 200/200 & 24.50 & 24.49 & 1.57 & 1.51 & 42.10 & 42.17 & 0.11 & 0.02 \\
room0 & 200/200 & 26.32 & 26.32 & 3.25 & 3.20 & 34.25 & 34.28 & -0.16 & -0.19 \\
\midrule
\textcolor{sea}{\textbf{Mean (Standard)}} & 8 scenes & \textbf{55.98} & 56.14 & 36.88 & \textbf{31.39} & 23.98 & \textbf{24.09} & 14.04 & \textbf{6.32} \\
\textcolor{clay}{\textbf{Mean (Fast)}} & 8 scenes & \textbf{62.76} & 63.20 & 37.72 & \textbf{31.83} & 23.99 & \textbf{24.11} & 11.72 & \textbf{3.09} \\
\bottomrule
\end{tabular*}
\end{table*}

\subsection{Long-Horizon Geometry Retention}
\label{sec:exp_onesided}

\paragraph{Which updates change earlier views?}
\label{sec:diagnostic}
We partition ScanNet \texttt{0106} into quarters Q1--Q4. In a Q4 snapshot, we cap both semi-axes of Q1 disks at their Q1 values while holding other parameters fixed. We alternate diagnostic cameras between two sets. On the first, sequential substitution in rendering order identifies expansions that hurt Q1 and help Q4. Reversing those expansions on the second changes Q1/Q4 L1 by $-29.16/+44.21$\,mm (Standard, three-seed means). This retrospective test depends on substitution order and correlated views. It supplies no online selection rule.

A separate Q1-to-Q3 Shapley analysis evaluates all $2^5$ combinations of changes to old centers, scales, rotations, opacities, and new disk additions. Center motion contributes $1.05/0.50$\,mm (Standard/Fast), scale changes $18.40/6.57$\,mm, and additions $34.59/20.90$\,mm.

An independent Q2-to-Q3 replay uses $2^3$ combinations of changes to Q1 disks, changes to Q2 disks, and Q3 additions. The last group accounts for $32.21$ of $50.00$\,mm under Standard and $18.55$ of $27.64$\,mm under Fast. These contributions quantify changes in rendered depth without identifying which disks intrude from behind.

\paragraph{Does one-sided mapping preserve early geometry?}
We revisit the same early cameras at two checkpoints with the replay policy fixed across configurations (Table~\ref{tab:side}). Across six ScanNet and two Replica scenes, mean drift falls from $14.04$ to $6.32$\,mm under Standard and from $11.72$ to $3.09$\,mm under Fast. Final L1 falls by $5.49$ and $5.89$\,mm, respectively. All 16 scene--schedule means improve in final L1 and PSNR (three paired seeds, 96 runs).

Could query-time culling alone suffice? Our comparison also changes initialization, insertion and training visibility, so it measures only their joint effect.

\begin{table*}[t]
\centering
\caption{\textbf{Same-map TSDF mesh readout with ray-depth dispersion ($\sigma_z < 0.50$\,m).} Raw and $\sigma_z$-filtered meshes are fused from the \emph{exact same} final maps and renderings (3-seed means, 5/512\,m voxels, 4\,cm truncation, 30\,m far clip, no opacity cutoff). ScanNet is evaluated in native coordinates; Replica uses frustum culling and ICP. Normal rejection measures the fraction of accurate, well-covered sensor rays ($0.2<Z<8$\,m, opacity $\ge 0.5$, absolute error $<5$\,cm) discarded by $\sigma_z$. Enabling $\sigma_z$ adds only $0.006$--$0.042$\,ms per query.}
\label{tab:sigma}
\tabstyle
\begin{tabular*}{\textwidth}{@{\extracolsep{\fill}}llrrrrrrrr@{}}
\toprule
& & \multicolumn{3}{c}{Raw Readout} & \multicolumn{3}{c}{$\sigma_z < 0.50$\,m Readout} & & Normal\\
\cmidrule(lr){3-5}\cmidrule(lr){6-8}
Scene & Schedule & Acc (mm)$\downarrow$ & Comp (mm)$\downarrow$ & F1 (\%)$\uparrow$ & Acc (mm)$\downarrow$ & Comp (mm)$\downarrow$ & F1 (\%)$\uparrow$ & $\Delta$F1 (pp)$\uparrow$ & Rej. (\%)$\downarrow$\\
\midrule
ScanNet 0054 & \textcolor{sea}{Standard} & 47.48 & 23.65 & 89.02 & \textbf{38.26} & 23.90 & \textbf{90.68} & \textbf{+1.66} & 0.233 \\
ScanNet 0054 & \textcolor{clay}{Fast} & 48.46 & 23.68 & 88.91 & \textbf{39.31} & 23.82 & \textbf{90.66} & \textbf{+1.75} & 0.149 \\
\addlinespace[2pt]
ScanNet 0059 & \textcolor{sea}{Standard} & 172.51 & 25.89 & 74.21 & \textbf{148.66} & \textbf{25.43} & \textbf{75.55} & \textbf{+1.35} & 0.005 \\
ScanNet 0059 & \textcolor{clay}{Fast} & 165.99 & 26.00 & 74.78 & \textbf{153.87} & \textbf{25.87} & \textbf{75.41} & \textbf{+0.63} & 0.004 \\
\addlinespace[2pt]
ScanNet 0106 & \textcolor{sea}{Standard} & 299.30 & 30.70 & 63.72 & \textbf{296.47} & \textbf{29.76} & \textbf{65.89} & \textbf{+2.18} & 0.642 \\
ScanNet 0106 & \textcolor{clay}{Fast} & 293.04 & 30.35 & 64.00 & \textbf{289.31} & \textbf{29.42} & \textbf{65.78} & \textbf{+1.78} & 0.550 \\
\addlinespace[2pt]
Replica room0 & \textcolor{sea}{Standard} & 14.71 & 34.92 & 93.79 & 14.71 & \textbf{34.87} & \textbf{93.81} & +0.03 & 0.0001 \\
Replica room0 & \textcolor{clay}{Fast} & 14.89 & 34.82 & 93.75 & \textbf{14.86} & \textbf{34.80} & \textbf{93.76} & +0.01 & 0.0001 \\
\bottomrule
\end{tabular*}
\end{table*}

On \texttt{0106}, Standard drift falls from $82.95$ to $31.07$\,mm (Table~\ref{tab:side}). Excluding this scene, drift and final L1 still fall by $1.41$ and $1.47$\,mm. Immediate L1 worsens on \texttt{0054} ($+2.69/+5.14$\,mm, Standard/Fast) and \texttt{0000} ($+0.84/+1.30$\,mm).

\subsection{Geometric Reliability}
\label{sec:exp_sigma}
Does filtering sacrifice coverage? We fuse identical renderings with and without the $\sigma_z<0.50$\,m test (Table~\ref{tab:sigma}). Across six ScanNet scene--schedule pairs, accuracy error falls by $2.8$--$23.8$\,mm and F1 rises by $0.63$--$2.18$ points. Completeness error rises by $0.14$--$0.25$\,mm on \texttt{0054}. Rejection of accurate covered rays stays below $0.65\%$ on ScanNet and near $0.0001\%$ on Replica \texttt{room0}. A sharp but biased surface can still pass.

\begin{table*}[t]
\centering
\caption{\textbf{Application-driven edits under Standard.} Panel A uses offline masks. Timings are medians from rotating single-GPU repeats with paired changes relative to the unmasked engine. Panel B compares held-out region errors immediately after an edit and at sequence end on the same views. GPU times span staging or marking deletions through commit. History invalidation affects 44/50 distinct observations for placement/removal, including recent frames outside the replay bank. Quality metrics average three seeds.}
\label{tab:tx}
\tabstyle
\begin{tabular*}{\textwidth}{@{\extracolsep{\fill}}llrrrrr@{}}
\toprule
\multicolumn{7}{@{}l}{\textbf{Panel A: Transient Occluder Write Isolation (\texttt{masked\_push})}} \\
\addlinespace[1.5pt]
Sequence & Mode & Ghost Rate (\%)$\downarrow$ & Occl.\ L1 (mm)$\downarrow$ & Static L1 (mm)$\downarrow$ & ms/frame & Paired $\Delta t$ \\
\midrule
TUM \texttt{walking\_xyz} & \texttt{single} (unmasked) & 32.410 & 201.62 & 163.82 & 10.58 & 0.00\% \\
 & \texttt{zero} (empty mask) & 33.439 & 207.17 & 168.05 & 11.07 & +3.29\% \\
 & \textcolor{sea}{\textbf{\texttt{masked\_push}}} & \textbf{3.165} & \textbf{59.84} & \textbf{63.05} & \textbf{9.39} & \textbf{-11.29\%} \\
\addlinespace[2pt]
Bonn \texttt{crowd} & \texttt{single} (unmasked) & 1.012 & 29.10 & 28.12 & 12.60 & 0.00\% \\
 & \texttt{zero} (empty mask) & 1.407 & 30.41 & 29.14 & 13.08 & +4.30\% \\
 & \textcolor{sea}{\textbf{\texttt{masked\_push}}} & \textbf{0.297} & \textbf{25.81} & \textbf{25.51} & \textbf{10.99} & \textbf{-13.68\%} \\
\midrule
\multicolumn{7}{@{}l}{\textbf{Panel B: Persistent Scene Edits via GPU Row Transactions \& History Invalidation}} \\
\addlinespace[1.5pt]
Sequence & Arm & After L1 (mm)$\downarrow$ & Final L1 (mm)$\downarrow$ & Final PSNR (dB)$\uparrow$ & Good $\le10$\,cm (\%)$\uparrow$ & GPU Commit (ms) \\
\midrule
Bonn \texttt{placing} & \texttt{single} & 19.50 & 62.07 & 15.44 & 73.38 & --- \\
 & \texttt{masked\_only} & 25.26 & 66.45 & 15.49 & 72.91 & --- \\
 & \texttt{tx\_no\_hist} & 9.34 & 30.19 & 18.36 & 92.43 & 2.61 \\
 & \textcolor{sea}{\textbf{\texttt{tx\_full}}} & \textbf{7.60} & \textbf{19.18} & \textbf{18.36} & \textbf{96.73} & \textbf{0.72} \\
\addlinespace[2pt]
Bonn \texttt{removing} & \texttt{single} & 13.42 & 85.27 & 17.14 & 71.05 & --- \\
 & \texttt{masked\_only} & 14.39 & 105.54 & 15.21 & 51.91 & --- \\
 & \texttt{tx\_no\_hist} & 12.11 & 29.35 & 20.31 & \textbf{100.00} & 2.35 \\
 & \textcolor{sea}{\textbf{\texttt{tx\_full}}} & \textbf{12.74} & \textbf{14.98} & \textbf{21.90} & 99.87 & \textbf{2.32} \\
\bottomrule
\end{tabular*}
\end{table*}

\subsection{Persistent Scene Changes and Dynamic Isolation}
\label{sec:exp_tx}

\paragraph{Write isolation and kernel verification.}
In controlled $20$-frame $\pm0.35$\,m depth-bias stress tests on \texttt{0059} and \texttt{room0}, comparing masked biased streams against masked clean streams yields write leakage in $[-0.005, +0.000]$\,mm (sub-$0.01$\,mm isolation). Transaction unit tests pass \texttt{compute-sanitizer --tool memcheck} with $0$ errors, all $226$ compiled \texttt{ptxas} entries report $0$\,B register spill, and every run holds $\Delta\text{Graph}=0$.

\paragraph{Transient occluders.}
We use masks computed offline by multi-view depth voting on the training stream. Mask generation is excluded from backend timing. On held-out views, we use training views to identify background rays previously occluded by at least $15$\,cm in two or more observations. We count a ghost when predicted depth is positive and more than $10$\,cm nearer than the reference. This is a geometric proxy for residual foreground.

On TUM \texttt{walking\_xyz}, masking alone reduces this rate from $32.41\%$ to $3.17\%$ and occluded-region L1 from $201.62$ to $59.84$\,mm (Table~\ref{tab:tx}, panel A). On Bonn \texttt{crowd}, the rate falls from $1.01\%$ to $0.30\%$. With empty masks, enabling transactions costs $6.39$--$7.34\%$ in the first sweep and $3.29$--$4.30\%$ in repeats. Real masks change the workload by excluding pixels.

\paragraph{Persistent edits, history invalidation, and rollback.}
Once a box has left the scene, is it enough to delete its disks? On Bonn, the application supplies event times and box polygons from training images. We lift the polygons with training depth and reserve held-out regions for scoring. After removal, the unmasked map initially fits the exposed background to within $13.42$\,mm on average. By sequence end, error on the same views reaches $85.27$\,mm. Masking the moving foreground alone leaves the original disks intact (Table~\ref{tab:tx}, panel B).

Editing disks alone lowers final error to $30.19$\,mm for placement and $29.35$\,mm for removal. Invalidating stale observations as well brings these errors to $19.18$ and $14.98$\,mm.

These full runs can reach the edit with different maps. To compare the operations from the same starting point, we also branch from matched pre-edit states. Disk edits reduce final L1 by $27.36/65.17$\,mm on average (placement/removal). History invalidation contributes a further $5.32/5.68$\,mm. For removal, its effect ranges from $-10.71$ to $+1.43$\,mm across seeds, including one regression.

In a separate removal preview at frame 64, proposed edits change $22.7$--$24.4$ thousand pixels by more than $5$\,cm. Discarding the proposal before commit leaves parameters, IDs, update counts and optimizer moments bitwise unchanged across three seeds. Rendered depth differs by $0.00002$--$0.00046$\,mm MAE.

For placement and removal, GPU row operations take $0.72/2.32$\,ms, whereas projecting and invalidating history costs $135.47/241.04$\,ms. The complete events average $136.38/244.48$\,ms, excluding external annotation and the next cache upload. These pauses occur at edit boundaries.

\begin{table*}[t]
\centering
\caption{\textbf{Closed-loop mapping in ActiveGS}~\cite{jin2024activegs}. Scene means under a 300\,s mission budget. Speedup compares mean mapping time per update. We evaluate 1,000 fixed test poses per scene and measure mesh F1 at 2\,cm.}
\label{tab:activegs}
\tabstyle
\begin{tabular*}{\textwidth}{@{\extracolsep{\fill}}llrrrrrrrr@{}}
\toprule
Dataset & Mapper & ms/update$\downarrow$ & Speedup & Updates & Explored (\%) & PSNR (dB)$\uparrow$ & SSIM$\uparrow$ & MAE (mm)$\downarrow$ & F1 (\%)$\uparrow$\\
\midrule
Replica (8) & Original & 861.52 & $1.00\times$ & 147.9 & 76.61 & 32.65 & 0.9243 & 8.10 & 93.97\\
 & \textcolor{sea}{\textbf{Ours}} & 47.94 & $17.97\times$ & 347.1 & 76.61 & 34.54 & 0.9446 & 6.61 & 94.66\\
\midrule
MP3D (5) & Original & 850.52 & $1.00\times$ & 145.8 & 67.59 & 23.72 & 0.7726 & 89.35 & 64.13\\
 & \textcolor{sea}{\textbf{Ours}} & 69.53 & $12.23\times$ & 292.8 & 68.49 & 25.99 & 0.8233 & 76.78 & 68.78\\
\midrule
HM3D (10) & Original & 889.71 & $1.00\times$ & 139.5 & 24.09 & 20.54 & 0.6781 & 321.09 & 24.03\\
 & \textcolor{sea}{\textbf{Ours}} & 66.91 & $13.30\times$ & 284.0 & 28.44 & 22.79 & 0.7473 & 190.72 & 26.90\\
\midrule
All (23) & Original & 871.39 & $1.00\times$ & 143.8 & 51.82 & 25.44 & 0.7843 & 161.85 & 57.08\\
 & \textcolor{sea}{\textbf{Ours}} & 60.88 & $14.31\times$ & 307.9 & 53.90 & 27.57 & 0.8324 & 101.91 & 59.57\\
\bottomrule
\end{tabular*}
\end{table*}

\subsection{Closed-Loop Active Mapping}
\label{sec:activegs}

\emph{Does faster mapping yield more views?}
We replace the mapper in ActiveGS~\cite{jin2024activegs} and retain its confidence planner with 100 candidates. Each scene starts from the same pose and seed (42). The 300\,s budget includes mapping, planning and simulated travel. We compare against archived runs on the same GPU model (RTX~3090). Timed updates include insertion, optimization, visibility and pruning, excluding voxel updates and scoring.

The ActiveGS adapter uses two-sided insertion and training with a 5\,cm semi-axis cap. Both use ten rounds of up to eight views. ActiveGS resets Adam per update and steps once per round. We retain moments across updates and step every one or two views.

Across 23 scenes, mapping time falls from 871.39 to 60.88\,ms per update ($14.31\times$), while mean updates rise from 143.8 to 307.9 ($2.14\times$, Table~\ref{tab:activegs}). Exploration rises from 51.82 to 53.90\%. PSNR improves in 20 scenes but drops by 2.39\,dB on HM3D \texttt{y9hTuugGdiq}. The scores reflect both trajectory and mapper changes.

\subsection{Design Boundary and Limitations}
\label{sec:exp_boundary}

\paragraph{Why semantic commit policy stays outside the core.}
We also tested a photometric-parallax policy for automatic commits. In 12 controlled $\pm0.35$\,m depth faults, we observed no false insertions or deletions in the target regions. Yet the same policy suppressed valid updates on low-texture Bonn objects. In that separate study, final placement/removal errors reached $304.8/305.1$\,mm versus $65.8/90.2$\,mm without the policy. This failure motivates leaving event detection to the application.

\paragraph{Remaining limitations.}
Immediate depth can deteriorate despite final gains. The facing test assumes opaque, oriented surfaces. The fixed-pose experiments use a 1.5M-disk capacity and a 48-view bank. Live tracking and unbounded maps remain untested. History projection can interrupt real-time service.

\section{Conclusion}
\label{sec:conclusion}

A mapper can finish with a better surface and still give a worse answer when a camera first arrives. On Replica, both schedules improve final depth accuracy at $23.59\times$ and $41.83\times$ the baseline mapping speed, yet both leave a gap in first-visit accuracy. Orienting disks at birth helps retain earlier views. Measuring depth dispersion lets a consumer reject ambiguous surfaces. When a scene changes, editing the disks is only half the job. The mapper must also know which parts of its own history to stop trusting.

\clearpage
\balance
{\small\sloppy
\bibliographystyle{plain}
\bibliography{refs}
}

\end{document}